\documentclass[times, review, 10pt]{elsarticle}

\usepackage{setspace}
\usepackage[numbers]{natbib}
\usepackage{amsmath,amsfonts}
\usepackage{color}
\usepackage{amssymb}
\usepackage{amsmath}

\usepackage{booktabs}
\usepackage{multirow}
\usepackage{amssymb}
\usepackage{array}
\usepackage{paralist}       
\usepackage{amsmath} 
\usepackage{url}
\usepackage{stfloats}
\usepackage{subcaption}

\usepackage{amsmath,amsfonts}
\usepackage{algorithm}
\usepackage{algorithmic}
\usepackage{array}
\usepackage{textcomp}
\usepackage{stfloats}
\usepackage{url}
\usepackage{verbatim}
\usepackage[table]{xcolor}
\usepackage{graphicx}
\usepackage{booktabs}
\usepackage{multirow}
\usepackage{bbding}
\usepackage{caption}
\usepackage{subcaption}
\usepackage{tabularx, booktabs}

\newcommand{\etal}{\textit{et}~\textit{al}.} 
\journal{Elsevier}

\begin{document}
\definecolor{gray}{rgb}{0.5, 0.5, 0.5}  
\begin{frontmatter}



\title{Learning Fine-Grained Class-Aware Background Modeling for Point-Supervised Temporal Action Localization}






\author[1]{Yunchuan Ma}
\author[1]{Laiyun Qing\corref{cor}}
\ead{lyqing@ucas.ac.cn}
\author[1]{Guorong Li}
\author[1]{Qingming Huang}
\cortext[cor]{Corresponding author}

\address[1]{University of Chinese Academy of Sciences, Beijing, 100190, China}

\begin{abstract}
Point-supervised temporal action localization (PTAL) aims to localize action instances in untrimmed videos using only one annotated timestamp per instance, providing an efficient alternative to fully supervised approaches. Despite recent advances, existing PTAL methods primarily focus on action modeling while typically treating all background snippets as a unified, class-agnostic category. This strategy captures generic background patterns but overlooks category-specific background cues, potentially assigning high background scores to actual action snippets and failing to distinguish confusing background regions. To address this limitation, we propose Class-Aware Background Modeling (CABM), which incorporates category-specific information into background modeling at both the supervision and representation levels. Specifically, we generate class-aware pseudo-background labels to supervise a class-aware background classifier, enabling fine-grained discrimination of background snippets associated with different action categories. Furthermore, we construct class-aware background prototypes to capture category-specific background patterns and enhance snippet representations. The resulting class-aware background predictions are then combined with conventional class-agnostic background predictions to exploit their complementary information. Extensive experiments on four benchmarks, including THUMOS14, GTEA, BEOID, and ActivityNet-1.3, demonstrate the effectiveness of the proposed method and its competitive performance against state-of-the-art approaches.

\end{abstract}

\end{frontmatter}



\section{Introduction}
Temporal action localization (TAL) is an important research topic in video understanding~\cite{pr1}, aiming to identify action instances and localize their temporal boundaries in untrimmed videos.
Benefiting from precisely annotated action boundaries, conventional fully supervised temporal action localization (FTAL) methods~\cite{pr4,pr5} have made significant progress. However, obtaining frame-level annotations for action instances is labor-intensive and time-consuming.
To alleviate the burden of annotation, increasing attention has been paid to weakly supervised temporal action localization (WTAL)~\cite{pr2,pr3,NoCo}, where only video-level labels are available for training. Despite notable advances, its performance remains limited due to the lack of fine-grained temporal annotations.

To bridge the gap between annotation efficiency and localization performance, point-supervised temporal action localization (PTAL)~\cite{tmm1} has emerged as a promising alternative, requiring only one labeled timestamp for each action instance.
SF-Net~\cite{SF-Net}, as a seminal work in this direction, introduces single-frame supervision into TAL and exploits an iterative mining strategy to construct pseudo action and background frames for training.
Inspired by this formulation, later studies have sought to improve PTAL from different perspectives.
LACP~\cite{LACP} focuses on action completeness modeling by generating dense proposal sequences via greedy optimization.
TSPNet~\cite{TSPNet} leverages the prior that point annotations are often close to action centers and develops a center-based scoring strategy for localization.
Liu~\textit{et al.}~\cite{SMBD} address the ambiguity of temporal boundaries through a multi-granular progressive boundary detection framework.
HR-Pro~\cite{HR-Pro} enhances proposal precision by jointly modeling snippet-level discrimination and instance-level refinement.
QROT~\cite{QROT} further improves PTAL by introducing query reformation and optimal transport into the framework.

\begin{figure}[H]
\centering
\includegraphics[width=\linewidth]{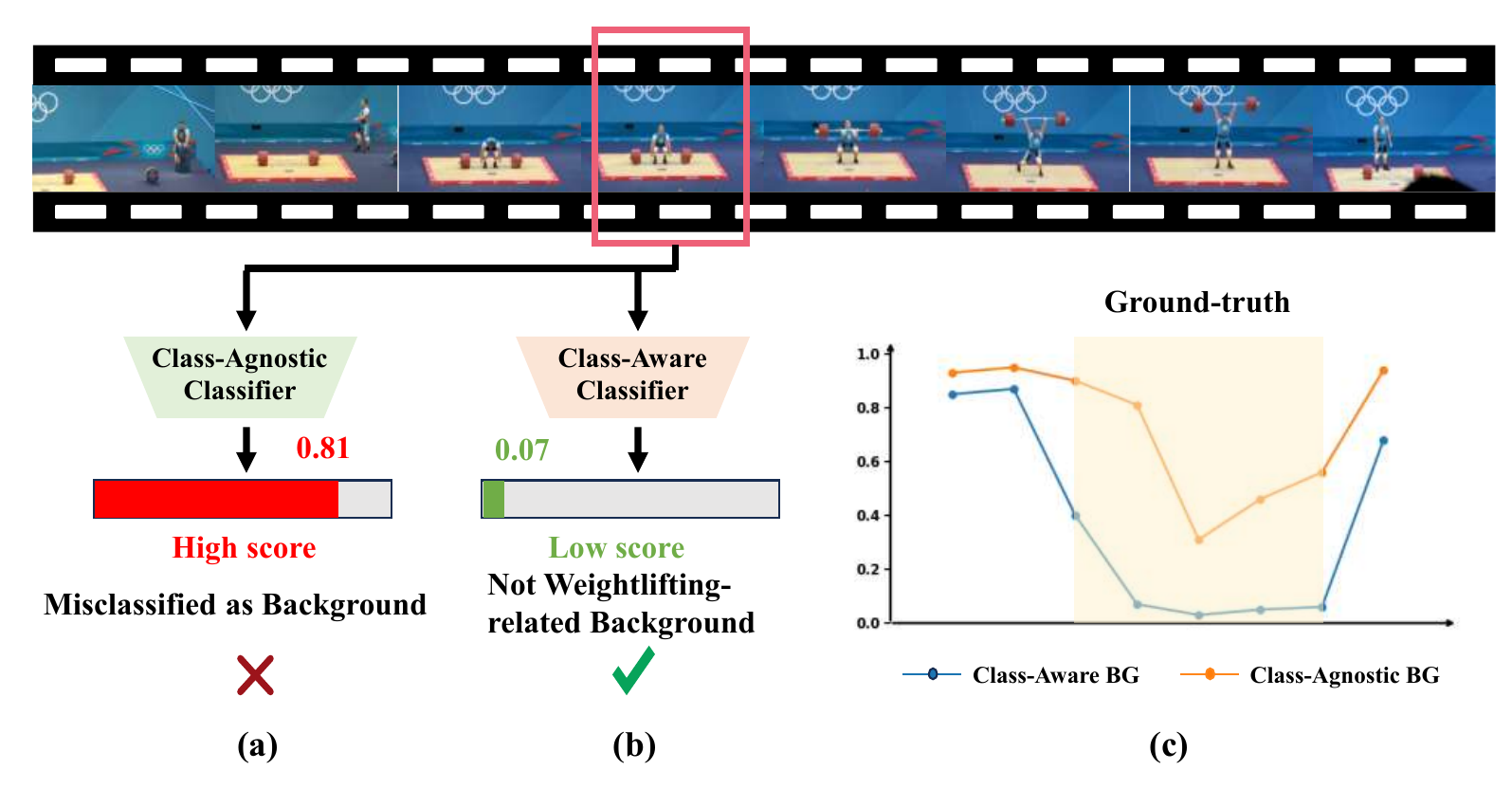}
\caption{Illustration of the motivation for class-aware background modeling. (a) The class-agnostic background classifier incorrectly assigns a high background score to a snippet from a ground-truth Weightlifting instance. (b) The class-aware background classifier assigns a substantially lower score to the same snippet. (c) Temporal comparison of class-aware and class-agnostic background scores, with the shaded region indicating the ground-truth Weightlifting instance.
}
\label{fig:insight}

\end{figure}    

Despite these advances, existing PTAL methods have largely focused on improving action modeling, while typically treating background snippets as a unified, class-agnostic category without explicitly capturing category-related background cues.
Although this strategy captures generic background patterns, it may assign high background scores to snippets belonging to ground-truth action instances.
As illustrated in Fig.~\ref{fig:insight}, taking Weightlifting as an example, some snippets belonging to ground-truth Weightlifting instances receive high background scores from the unified model, while their scores are substantially lower under Weightlifting-conditioned background modeling. 
Conversely, some background snippets unrelated to Weightlifting receive higher background scores from the unified model than from the Weightlifting-conditioned model.
These observations suggest that class-aware background modeling captures complementary cues that are not fully exploited by conventional unified background modeling.
Such category-specific cues may help distinguish action snippets from confusing background regions.
Motivated by this observation, we propose to complement conventional unified background modeling with class-aware background information to improve the discrimination between action instances and confusing background regions.

Based on these observations, we propose Class-Aware Background Modeling (CABM) for PTAL, which incorporates category-specific information into background modeling at both the supervision and representation levels.
Specifically, at the supervision level, we generate class-aware pseudo-background labels to train a class-aware background classifier, enabling finer-grained discrimination of background snippets associated with different action categories.
At the representation level, we construct class-aware background prototypes to enhance snippet representations by incorporating category-specific background patterns.
Furthermore, the resulting class-aware background predictions are combined with conventional class-agnostic background predictions, allowing the model to jointly exploit generic and category-specific background cues.

Our contributions are summarized as follows:
\begin{compactitem}
\item We identify the limitations of conventional class-agnostic background modeling in PTAL, which overlooks category-specific background cues. We further demonstrate that class-aware background information provides complementary cues for distinguishing action snippets from confusing background regions.

\item We propose Class-Aware Background Modeling (CABM), which incorporates category-specific information into background modeling at both the supervision and representation levels. Specifically, we generate class-aware pseudo-background labels to supervise a class-aware background classifier and construct class-aware background prototypes to enhance snippet representations. Furthermore, we integrate the resulting class-aware background predictions with conventional class-agnostic background predictions to jointly exploit generic and category-specific background information.

\item Extensive experiments on four widely used benchmarks, including THUMOS14, GTEA, BEOID, and ActivityNet-1.3, demonstrate the effectiveness of the proposed method compared with state-of-the-art approaches.
\end{compactitem}

\section{Related Work}

\subsection{Fully-Supervised Temporal Action Localization}

In FTAL, each action instance is provided with explicit temporal boundary annotations, allowing the model to learn from accurately labeled action intervals.
Over the years, different localization paradigms have been developed to exploit such supervision.
For instance, proposal-based frameworks~\cite{BSN,BMN} follow a candidate generation and evaluation pipeline, where temporal proposals are constructed and further assessed to determine their localization quality.
Alternatively, proposal-free approaches, such as ActionFormer~\cite{actionformer}, formulate temporal localization as a direct prediction task, estimating action categories and boundaries from temporal feature sequences.
While both paradigms benefit from precise temporal supervision and achieve strong localization results, obtaining boundary annotations for all action instances remains expensive, posing a major obstacle to the efficient construction of large-scale annotated datasets.

\subsection{Weakly-Supervised Temporal Action Localization}

Unlike fully-supervised approaches, WTAL learns temporal action localization models from video-level category labels, without access to the temporal extents of individual action instances.
To discover action-related segments under such weak supervision, multiple instance learning (MIL) has been widely adopted, which uses the most confident snippet predictions to estimate video-level action categories.
Beyond MIL-based strategies, attention mechanisms provide another way to identify potentially relevant temporal regions.
UntrimmedNets~\cite{wang2017untrimmednets} utilizes soft attention to select discriminative segments, while HAM-Net~\cite{HAM-Net} introduces hybrid attention to encode action completeness. ASCN~\cite{ASCN} extends this strategy by incorporating frame differences to capture local temporal dependencies.
Although these methods have achieved promising results, learning precise action boundaries remains challenging without frame-level supervision, and their localization performance generally falls behind that of fully-supervised approaches.

\subsection{Point-Level Weakly-Supervised Temporal Action Localization}

PTAL utilizes sparse point annotations, with only one labeled timestamp required for each action instance, to reduce the annotation burden of temporal action localization.
Existing studies have explored various strategies to exploit these annotations, including action classification enhancement, pseudo-label mining, and temporal proposal refinement.
LACP~\cite{LACP} exploits pseudo-background labels together with point annotations to identify optimal temporal sequences for learning action completeness.
CRRC-Net~\cite{crrc-net} improves classification reliability through class-specific prototype construction and iterative updating.
For temporal localization, TSPNet~\cite{TSPNet} utilizes the tendency of point annotations to fall near action centers to improve proposal quality assessment, while HR-Pro~\cite{HR-Pro} further refines classification-based proposals through instance-level feature learning.
Recently, QROT~\cite{QROT} integrates query reformation with optimal transport to improve localization performance under point supervision.
Beyond semantic priors derived from action labels, TRA~\cite{TRA} leverages point-guided text refinement and multimodal contrastive learning to enrich visual representations with textual semantics.
Another line of research~\cite{multi-task-ptal} focuses on enhancing temporal consistency through three self-supervised tasks, namely action completion, action order understanding, and action regularity understanding.
Although these methods have improved action modeling and localization from different perspectives, background modeling is generally performed in a class-agnostic manner.
In contrast, our work focuses on exploiting category-specific background characteristics, introducing class-aware background modeling to complement conventional unified background modeling and enhance action-background discrimination.

\begin{figure*}[!t]
\centering
\includegraphics[width=\linewidth]{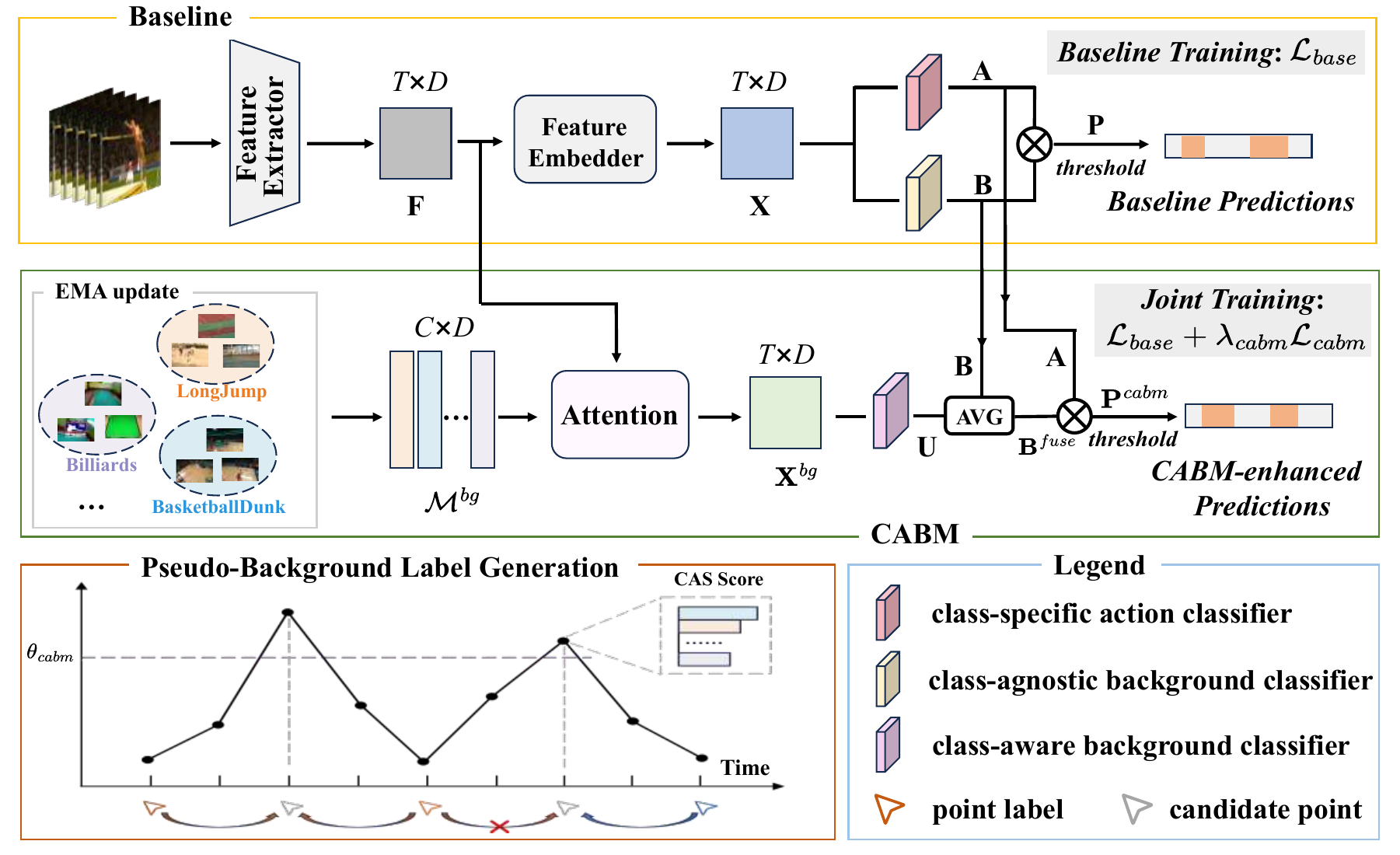}
\caption{Overall architecture of the proposed Class-Aware Background Modeling (CABM) framework. The top panel illustrates the baseline, which extracts snippet features and produces class-specific action scores and class-agnostic background scores. The middle panel presents the proposed CABM branch, where class-aware background prototypes are maintained and updated via an exponential moving average (EMA) strategy. An attention module leverages these prototypes to enhance snippet representations for class-aware background prediction. The resulting class-aware background scores are averaged with the class-agnostic background scores to obtain fused background scores. In both branches, action scores are refined through element-wise multiplication with the complement of the corresponding background scores. The bottom-left panel illustrates the generation of class-aware pseudo-background labels based on point annotations, background scores, and class activation sequences (CAS). These labels guide background prototype construction and supervise the class-aware background classifier.}
\label{fig:method}
\end{figure*}

\section{Method}

\subsection{Preliminaries}

\noindent\textbf{Problem Definition.}
In point-level weakly supervised temporal action localization, each action instance in a training video is represented by a timestamp $t$ and its corresponding category label $y$, while its temporal boundaries remain unannotated. Given the sparse annotations $\mathcal{P}$, the objective is to train a model to localize action instances in an untrimmed video, with each prediction expressed as $(s, e, \hat{y}, c)$. Here, $s$ and $e$ specify the temporal boundaries, $\hat{y}$ represents the estimated action category, and $c$ denotes the confidence score.

\noindent\textbf{Baseline Setup.}
The input video is divided into $T$ temporal snippets, with each snippet spanning 16 consecutive frames. For visual representation extraction, we adopt a pre-trained I3D network to obtain RGB and optical flow features for each snippet, following prior methods~\cite{SF-Net, LACP}. The features from the two modalities are concatenated along the channel dimension, producing a feature sequence $\mathbf{F}\in{\mathbb R}^{T\times D}$, where $D$ denotes the dimensionality of each snippet-level representation.

Subsequently, an embedding function is applied to $\mathbf{F}$ to obtain the embedded feature sequence $\mathbf{X}\in{\mathbb R}^{T\times D}$:
\begin{equation}
    \mathbf{X} = {Embed}(\mathbf{F})
\end{equation}
The embedding function is implemented using two transformer encoder layers, followed by a 1D convolutional layer and a ReLU activation.

The resulting features $\mathbf{X}$ are then fed into a snippet-level classifier, which produces two types of scores: class-specific activation sequence (CAS) scores $\mathbf{A} \in \mathbb{R}^{T\times C}$ and class-agnostic background scores $\mathbf{B} \in \mathbb{R}^{T}$. Here, $C$ represents the number of action categories. The classifier consists of a 1D convolutional layer followed by a Sigmoid activation function.

To incorporate background information into the final predictions, the CAS scores are combined with the complementary background scores via element-wise multiplication:
\begin{equation}
    {\mathbf{P}} = \mathbf{A}\otimes ({1}-\mathbf{B})
\end{equation}
The resulting prediction scores are then post-processed to generate temporal action proposals, as detailed in the inference stage of Section~\ref{Training and Inference}.

\noindent\textbf{Overview.}
Built upon the baseline, the proposed CABM incorporates category-specific background information into both representation learning and supervision.
Specifically, we generate class-aware pseudo-background labels based on point annotations and baseline predictions, which are used to construct background prototypes and supervise a class-aware background classifier.
The prototypes are further integrated into snippet representations through an attention mechanism to obtain class-aware background predictions.
Finally, these predictions are averaged with the original class-agnostic background predictions to refine action scores, enabling the model to exploit complementary background information.
The overall framework is illustrated in Figure~\ref{fig:method}.


\subsection{Class-Aware Pseudo-Background Label Generation}\label{sec:cbg_generation}
Although background snippets do not contain target actions, they may encode diverse semantic and contextual cues associated with different action categories. 
Treating all background snippets as a single class-agnostic category overlooks these fine-grained distinctions and limits the discrimination of category-specific background patterns. 
To address this limitation, we construct class-aware pseudo-background labels that associate candidate background snippets with specific action categories, facilitating subsequent background representation enhancement and class-aware background supervision.
We first apply a threshold $\theta_{cabm}$ to the background scores to identify candidate background snippets, retaining only those whose scores exceed the threshold.
The associated action categories are then determined according to their temporal relationships with the annotated action points and the corresponding CAS scores.
Specifically, candidate snippets occurring before the first annotated action point or after the last one are assigned the action category of the corresponding boundary point.
For candidate snippets located between two adjacent action points, we assign them to the common action category if both points belong to the same class. Otherwise, we compare the CAS scores of the two corresponding action categories at the candidate snippet and assign it to the category with the higher score.
This strategy is motivated by the observation that background snippets often contain scene or contextual information associated with particular action categories.
For instance, golf actions are more likely to occur on golf courses than on basketball courts, suggesting a stronger association between the corresponding background snippets and the golf category.
To provide reliable initial supervision, we construct the initial class-aware pseudo-background labels using the background scores and CAS predictions generated by a pre-trained baseline model.
During training, these pseudo-background labels are dynamically updated based on the current model predictions following the same generation strategy.

\subsection{Class-Aware Background Representation}

Although the class-aware pseudo-background labels associate background snippets with different action categories, individual snippet features typically capture only local background information, making it difficult to fully characterize category-associated background patterns across videos. 
Moreover, such features may be affected by appearance variations and pseudo-label noise, limiting their reliability for background modeling. 
To address these issues, we construct a class-aware background prototype memory to aggregate background information associated with the same action category across different videos. 
The resulting prototypes provide representative category-associated background patterns, which are further used to enhance snippet representations.

Specifically, the memory maintains one background prototype for each action category and is updated online throughout training.
Formally, we denote the prototype for category $c$ as $\mathbf{m}_c^{bg}\in\mathbb{R}^{D}$, where $c=1,2,\ldots,C$.
To initialize the prototypes, we leverage the class-aware pseudo-background labels to collect the corresponding snippet features from all training videos.
Let $\{\mathbf{x}_{i,c}^{bg,(0)}\}_{i=1}^{N_c^{bg}}$ denote the initial features of pseudo-background snippets associated with action category $c$, where $N_c^{bg}$ is the number of corresponding snippets. The initial prototype is computed as:
\begin{equation}
\mathbf{m}_c^{bg,(0)}
=
\frac{1}{N_c^{bg}}
\sum_{i=1}^{N_c^{bg}}
\mathbf{x}_{i,c}^{bg,(0)}.
\end{equation}
During training, the background prototypes are updated online using snippet features selected according to the dynamically generated class-aware pseudo-background labels.
Specifically, at each update step, we aggregate the features of snippets associated with category \(c\) to obtain \(\bar{\mathbf{x}}_c^{bg,(k)}\), which is then used to update the corresponding prototype via an exponential moving average (EMA):
\begin{equation}
\mathbf{m}_c^{bg,(k)}
=
\mu\mathbf{m}_c^{bg,(k-1)}
+
(1-\mu)\bar{\mathbf{x}}_c^{bg,(k)},
\end{equation}
where \(k\) denotes the current update step and \(\mu\) is the momentum coefficient.
If no corresponding pseudo-background snippet is available, the prototype remains unchanged.

With the class-aware background prototypes, we further enhance snippet representations by incorporating category-associated background information.
Specifically, given the snippet-level
feature sequence $\mathbf{F}\in\mathbb{R}^{T\times D}$, we
    organize the background prototypes into a matrix:
\begin{equation}
\mathcal{M}^{bg}
=
[\mathbf{m}_1^{bg};\mathbf{m}_2^{bg};\ldots;\mathbf{m}_C^{bg}]
\in\mathbb{R}^{C\times D}.
\end{equation}
To incorporate background prototype information into video snippet representations, we adopt an attention mechanism. Specifically, a linear layer \(f_q\) is employed to project the snippet features into queries, while the concatenated snippet features and background prototypes are projected into keys and values through separate linear layers \(f_k\) and \(f_v\), respectively:
\begin{equation}
\begin{aligned}
\mathbf{Q} &= f_q(\mathbf{F}),\\
\mathbf{K} &= f_k([\mathbf{F};\mathcal{M}^{bg}]),\\
\mathbf{V} &= f_v([\mathbf{F};\mathcal{M}^{bg}]).
\end{aligned}
\end{equation}
Here, $[;]$ denotes concatenation along the snippet dimension.
Based on these representations, we calculate the scaled dot-product attention weights as:
\begin{equation}
\mathbf{attn}
=
\operatorname{softmax}
\left(
\frac{\mathbf{Q}\mathbf{K}^{T}}{\sqrt{d}}
\right),
\end{equation}
where $d$ denotes the dimensionality of the query and key
representations.
The attention-weighted value representations are subsequently
processed by a feed-forward network (FFN) consisting of two
fully connected layers with a GELU activation in between.
The resulting features are then added to the input snippet
features $\mathbf{F}$ through a residual connection, followed
by layer normalization (LN), yielding the enhanced
representations $\mathbf{X}^{bg}$.
These enhanced representations are subsequently fed into
the class-aware background classifier for fine-grained
background discrimination.

\subsection{Class-Aware Background Supervision}
Building upon the background-enhanced snippet representations, we introduce class-aware background supervision to improve the model's ability to distinguish background patterns associated with different action categories.
Specifically, we feed the enhanced snippet representations into a class-aware background classifier to predict background scores associated with different action categories for each snippet.
Unlike conventional class-agnostic background classifiers, which only determine whether a snippet belongs to the background, the proposed classifier further captures the associations between background snippets and different action categories, enabling fine-grained background discrimination.

To train the class-aware background classifier, we use the class-aware pseudo-background labels obtained in Section~\ref{sec:cbg_generation} as supervision.
Specifically, we employ a focal loss to learn discriminative background patterns associated with different action categories.
To mitigate the imbalance between positive and negative snippet-category pairs, we normalize their respective loss terms separately before summing them.
Accordingly, the class-aware background classification loss is formulated as:
\begin{equation}
\begin{aligned}
\mathcal{L}_{cabm}^{}
=&\frac{1}{N_{cbg}^{+}}
\sum_{(t,c)\in\Omega_{cbg}^{+}}FL(\mathbf{U}_{t,c})\\
&+
\frac{1}{N_{cbg}^{-}}
\sum_{(t,c)\in\Omega_{cbg}^{-}}FL(\mathbf{U}_{t,c}),
\end{aligned}
\end{equation}
where $\Omega_{cbg}^{+}$ and $\Omega_{cbg}^{-}$ denote the
positive and negative snippet-category pairs, respectively,
and $N_{cbg}^{+}$ and $N_{cbg}^{-}$ represent their
corresponding numbers. 
They are defined as follows:
\begin{equation}
\begin{aligned}
\Omega_{cbg}^{+}
&=
\left\{
(t,c)\mid
\tilde{y}_{t,c}^{bg}=1
\right\},\\
\Omega_{cbg}^{-}
&=
\left\{
(t,c)\mid
\tilde{y}_{t,c}^{bg}=0,\ 
\sum_{c'=1}^{C}\tilde{y}_{t,c'}^{bg}>0
\right\}.
\end{aligned}
\end{equation}
Here, \(\tilde{y}_{t,c}^{bg}\in\{0,1\}\) denotes the class-aware pseudo-background label, and \(\mathbf{U}_{t,c}\) represents the predicted background score for category \(c\) at snippet \(t\). \(FL(\cdot)\) denotes the focal loss function~\cite{focalloss} as the same in~\cite{LACP}.
The class-aware background classification loss is applied exclusively to pseudo-background snippets to focus on learning discriminative characteristics among different background categories.

To incorporate the class-aware background predictions into the final action scores, we combine the fine-grained background scores \(\mathbf{U}\) with the original class-agnostic background scores \(\mathbf{B}\) through element-wise averaging, yielding the fused background scores:
\begin{equation}
\mathbf{B}^{fuse}
=
\operatorname{AVG}(\mathbf{U},\mathbf{B}),
\end{equation}
where $\operatorname{AVG}(\cdot)$ denotes the element-wise
arithmetic averaging operation, and the class-agnostic
background scores $\mathbf{B}$ are broadcast along the
category dimension to match the shape of $\mathbf{U}$.
The fused background scores are then used to refine the
CAS action scores $\mathbf{A}$, producing the final prediction
scores:
\begin{equation}
\mathbf{P}^{{cabm}}
=
\mathbf{A}\otimes(1-\mathbf{B}^{fuse}),
\end{equation}
By combining class-aware and class-agnostic background predictions, the proposed strategy preserves the general background discrimination capability while exploiting category-specific contextual cues to improve action-background discrimination.

\subsection{Training and Inference}~\label{Training and Inference}

During training, we jointly optimize the baseline objective and the proposed class-aware background classification loss. The overall training objective is formulated as follows:
\begin{equation}
\mathcal{L}_{total}
=
\mathcal{L}_{base}
+
\lambda_{cabm}\mathcal{L}_{cabm},
\end{equation}
where $\mathcal{L}_{base}$ follows the original baseline loss formulation, with the original prediction scores replaced by the CABM-refined scores $\mathbf{P}^{cabm}$ in the corresponding loss terms.
The hyperparameter $\lambda_{cabm}$ controls the contribution of the class-aware background classification loss $\mathcal{L}_{cabm}$.
Although $\mathcal{L}_{cabm}$ is computed exclusively over pseudo-background snippets, annotated action snippets also provide implicit supervision for the class-aware background classifier through $\mathcal{L}_{base}$.
Specifically, encouraging high prediction scores for annotated actions drives the model to suppress the background responses associated with the corresponding action categories.

During inference, the learned background prototype memory is fixed and used to enhance the snippet representations.
The enhanced representations are then fed into the trained class-aware background classifier to obtain fine-grained background scores, without requiring pseudo-background label generation or further updates to the prototype memory.
The predicted class-aware background scores are then averaged with the original class-agnostic background scores to obtain the fused background scores, which are subsequently used to refine the CAS scores and generate the final prediction scores \(\mathbf{P}^{cabm}\).
We first identify the action categories present in the
input video using a video-level threshold $\theta_v$.
Specifically, for each action category, its video-level confidence is calculated by averaging the top-\(k_{act}\) snippet-level CAS scores in \(\mathbf{A}\).
Only categories with video-level confidence scores
exceeding $\theta_v$ are retained for subsequent
localization.
For each selected category, candidate action snippets are identified by applying a snippet-level threshold \(\theta_p\) to the corresponding category-specific scores in \(\mathbf{P}^{cabm}\).
Within each selected category, temporally consecutive
candidate snippets are grouped into action proposals.
The start and end times of each proposal are determined
by the temporal boundaries of its first and last snippets,
respectively.
Each proposal is assigned the corresponding action category $\hat{y}$, and its confidence score $c$
is computed using the outer-inner-contrast (OIC)
score~\cite{shou2018autoloc}.
Finally, Soft-NMS is applied to suppress redundant
proposals with high temporal overlap, yielding the final
localization results $(s,e,\hat{y},c)$.

\section{Experiments}

\subsection{Datasets and Evaluation}

Our approach is evaluated on four benchmark datasets for temporal action localization: THUMOS14~\cite{th14}, BEOID~\cite{beoid}, GTEA~\cite{gtea}, and ActivityNet-1.3~\cite{activitynet}. 
The main characteristics of these datasets are summarized below.

\noindent\textbf{THUMOS14}~\cite{th14} is a widely adopted benchmark for temporal action localization, comprising 413 untrimmed sports videos annotated with 20 action categories. Each video contains approximately 15 action instances on average. Following the conventional experimental protocol, 200 videos are used for training, while the remaining 213 videos are reserved for evaluation.

\noindent\textbf{BEOID}~\cite{beoid} is designed for operation-related action recognition and localization. The dataset contains 58 videos covering 34 operation categories, collected from six distinct environments. According to the standard partition, 46 videos are assigned to the training set and 12 videos to the test set.

\noindent\textbf{GTEA}~\cite{gtea} contains 28 untrimmed videos recorded in a kitchen environment, covering seven categories of fine-grained daily activities. We adopt the commonly used data partition, with 21 videos for training and the other 7 for testing.

\noindent\textbf{ActivityNet-1.3}~\cite{activitynet} is a large-scale action localization benchmark with 200 action categories. It provides 10,024 training videos, 4,926 validation videos, and 5,044 testing videos. On average, approximately 1.6 action instances are annotated in each video.

\noindent\textbf{Evaluation Metrics}.
We follow the standard evaluation protocol for temporal action localization and report mean Average Precision (mAP) under different Intersection over Union (IoU) thresholds across the four datasets.
A predicted action segment is considered a correct detection when its temporal IoU with the corresponding ground-truth segment exceeds the specified threshold and its predicted action category is correct.

\subsection{Implementation Details}

Following previous studies~\cite{SF-Net,LACP}, videos 
are divided into non-overlapping 16-frame snippets. 
A two-stream I3D network~\cite{i3d} pre-trained on 
Kinetics-400~\cite{k400} is used to extract RGB and optical flow 
features, which are concatenated to obtain 
2048-dimensional snippet representations.

The baseline adopts a feature embedding module consisting of two Transformer encoder layers with 8 attention heads each, followed by a 1D convolutional layer with a kernel size of 3 and a stride of 1.
We train the model for 1,000 
iterations with a batch size of 16 using Adam, 
with a learning rate of $1\times10^{-4}$ and a 
weight decay of $1\times10^{-3}$.
Built upon the baseline, CABM introduces an additional 
class-aware background modeling branch. Its attention module comprises two stacked cross-attention layers. The   prototype 
update momentum $\mu$, background selection threshold 
$\theta_{\mathrm{cabm}}$, and parameter 
$\lambda_{\mathrm{cabm}}$ are set to 0.999, 0.85, 
and 2, respectively. During inference, the video-level threshold $\theta_v$ 
is fixed at 0.5, while the snippet-level threshold 
$\theta_p$ is varied from 0 to 0.25 with an interval 
of 0.05.
All experiments are implemented in PyTorch and 
performed on a single NVIDIA RTX 3090 GPU.

\begin{table}[H]
\centering
\caption{
Performance comparison with existing methods on THUMOS14.
Both fully-supervised and weakly-supervised approaches are included for comprehensive evaluation.
For a consistent comparison, we use the same point annotations as those adopted in~\cite{LACP}.
Furthermore, following the boundary refinement strategy in~\cite{HR-Pro}, we incorporate proposal-based boundary adjustment to facilitate comparison with two-stage proposal-based methods~\cite{TSPNet, HR-Pro, dcm}.
$^{\dagger}$ denotes the results obtained with the additional proposal-based refinement.} 
\resizebox{\textwidth}{!}{
\begin{tabular}{c|l|ccccccc|ccc}
\hline\hline

\multirow{2}{*}{Supervision}       & \multicolumn{1}{c|}{\multirow{2}{*}{Method}} &
\multicolumn{7}{c|}{mAP@IoU (\%)}  & AVG  & AVG  & AVG  \\
    & \multicolumn{1}{c|}{}  & 0.1  & 0.2  & 0.3  & 0.4  & 0.5  & 0.6  & 0.7 & (0.1:0.5)  & (0.3:0.7) & (0.1:0.7)    \\
    \hline\hline
    
\multirow{5}{*}{\begin{tabular}{c}Full \\supervised\end{tabular}}
    & TCANet \small {(CVPR'21)}  & -  & -  & 60.6  & 53.2  & 44.6  & 36.8  & 26.7  & -  & 44.3 & -\\
    & BMN+CSA \small {(ICCV'21)} & -  & -  & 64.4  &58.0  & 49.2 & 38.2  & 27.8  & -  & 47.5 & -\\
     & GCM \small {(TPAMI'21)}  & 72.5  & 70.9  & 66.5  & 60.8  & 51.9  & -  & -  & 64.5  & - & -\\
     & VSGN \small {(ICCV'21)} & -  & -  & 66.7  &60.4  & 52.4 & 41.0  & 30.4  & -  & 50.2 & -\\
    & AFSD \small {(CVPR'21)} & -  & -  & 67.3  & 62.4  & 55.5  & 43.7  & 31.1  & -  & 52.0 & -\\
    \hline\hline
    
\multirow{6}{*}{\begin{tabular}{c}Weakly \\supervised\end{tabular}}
    & P-MIL \small {(CVPR'23)} & 71.8  & 67.5  & 58.9  &49.0  & 40.0 & 27.1  & 15.1  & 57.4  & 38.0 & 47.0\\
    & Zhou~\etal \small {(CVPR'23)}   & 74.0  & 69.4  & 60.7  & 51.8  & 42.7  & 26.2  & 13.1  & 59.7  &38.9  & 48.3\\
    & PivoTAL \small {(CVPR'23)} & 74.1  & 69.6  & 61.7  &52.1  & 42.8 & 30.6  & 16.7  & 60.1  & 40.8 & 49.6\\
    & ISSF \small{(AAAI'24)} &72.4 &66.9 &58.4 &49.7 &41.8 &25.5 &12.8 &57.8 &37.6 &46.8 \\
    &PVLR  \small{(MM'24)} &74.9 &69.9 &61.4 &53.1 &45.1 &30.5 &17.1 &60.9&-&50.3 \\
    &NoCo  \small{(AAAI'25)} &75.2 &70.7 &63.0 &54.1 &44.0 &31.7 &17.7 &61.4&42.1&50.9 \\

    \hline
    \multirow{16}{*}{\begin{tabular}{c}Point\\supervised\end{tabular}}
    &ARST~\cite{ARST} \small {(CVPR'19)} &24.3 &19.9 &15.9 &12.5 &9.0 &- &- &16.30 &- &- \\
    & SF-Net~\cite{SF-Net} \small {(ECCV'20)}  & 68.3  & 62.3  & 52.8  & 42.2  & 30.5  & 20.6  & 12.0   & 51.2  & 31.6  & 41.2\\
    & LACP~\cite{LACP} \small {(ICCV'21)}  & 75.7  & 71.4  & 64.6  & 56.5  & 45.3  & 34.5  &  21.8  & 62.7  &  44.5  & 52.8\\
    & BackTAL~\cite{backtal} \small {(TPAMI'21)} &-&-&54.4&45.5&36.3&26.2&14.8&-&35.4&- \\
    & CRRC-Net~\cite{crrc-net} \small{(TIP'22)} & 77.8  & 73.5  & 67.1  & 57.9  & 46.6  & 33.7  &  19.8  & 64.6  &  45.1  & 53.8\\
    & SMBD~\cite{SMBD} \small{(ECCV'24)} & -  & -  & 66.0  & 57.9  & 47.0  & 36.0  &  22.0  & 64.2  &  45.7  & -\\
    & SNPR~\cite{snpr} \small{(TIP'24)} & 77.9  & 73.9  & 66.6  & 59.4  & 48.6  & 36.7  &  22.7  & 65.3  &  46.8  & 55.1\\
    & AAPL~\cite{AAPL} \small{(AAAI'25)} & 64.3  & -  & 54.6  & -  & 35.2  & -  &  14.0  & -  &  -  & 42.8\\
    & $\textbf{Ours}$
& \textbf{83.1} & \textbf{79.5} & \textbf{73.8} & \textbf{64.5} & \textbf{53.7} & \textbf{41.1} & \textbf{24.2} & \textbf{70.9} & \textbf{51.5} & \textbf{60.0} \\
    \cline{2-12}
    & DCM~\cite{dcm} \small {(ICCV'21)}  & 72.3  & 64.7  & 58.2  & 47.1  & 35.9  & 23.0  & 12.8   & 55.6  & 35.4  & 44.9\\
    &SF-Net+{TSPNet}~\cite{TSPNet} \small {(CVPR'24)} &75.5 &- &57.9 &- &33.1 &- &12.3 &-&-&44.8 \\
    &BackTAL+{TSPNet}~\cite{TSPNet} \small {(CVPR'24)} &77.1 &- &63.5 &-&43.4 &-&19.7 &-&-&51.7 \\
    &  TSPNet~\cite{TSPNet} \small {(CVPR'24)}  & 82.3  & 77.6  & 70.1  & 60.0  & 49.4  & 37.6  & 24.5  & 67.9  &  48.3 &57.4 \\
    &  HR-Pro~\cite{HR-Pro} \small {(AAAI'24)}  & 85.6  & 81.6  & 74.3  & 64.3  & 52.2  & 39.8  & 24.8  & 71.6  &  51.1 &60.3 \\
    &  QROT~\cite{QROT} \small {(CVPR'25)}  & -  & -  & 73.1  & 64.4  & 54.3  & 41.3  & {27.4}  & 72.3  &  52.1 &- \\
    & $\textbf{Ours}^{\dagger}$
& \textbf{85.5} & \textbf{82.8} & \textbf{76.9} & \textbf{68.1} & \textbf{56.4} & \textbf{43.9} & \textbf{27.4} & \textbf{73.9} & \textbf{54.5} & \textbf{63.0} \\
    
    \hline\hline
    
\end{tabular}
}
\label{table:thumos_benchmark}
\end{table}

\begin{table}[H]
\centering
\caption{
Quantitative comparison on GTEA, BEOID, and ActivityNet-1.3.
$^{\dagger}$ indicates that proposal-based boundary refinement is applied, following the strategy adopted in~\cite{HR-Pro}.
}
\resizebox{\textwidth}{!}{
\begin{tabular}{l|ccccc|ccccc|cccc}
\hline
\hline
 & \multicolumn{5}{c|}{GTEA} & \multicolumn{5}{c|}{BEOID} & \multicolumn{4}{c}{ActivityNet1.3} \\
\hline
\multirow{2}{*}{Method}& \multicolumn{5}{c|}{mAP@IoU (\%)} & \multicolumn{5}{c|}{mAP@IoU (\%)} & \multicolumn{4}{c}{mAP@IoU (\%)} \\
\multicolumn{1}{c|}{} & 0.1  & 0.3  & 0.5  & 0.7 &AVG[0.1:0.7] & 0.1  & 0.3  & 0.5  & 0.7 &AVG[0.1:0.7] & 0.5  & 0.75  & 0.95 &AVG[0.5:0.95] \\
\hline 
SF-Net \small(ECCV'20) & 58.0  & 37.9  & 19.3  & 11.9  & 31.0 & 62.9  & 40.6  & 16.7  & 3.5  & 30.9 & - & - & - & - \\
LACP \small(ICCV'21) & 63.9  & 55.7  & 33.9  & {20.8}  & 43.5  & 76.9  & 61.4  & 42.7  & 25.1  & 51.8 & 40.4  & 24.6  & 5.7 & 25.1 \\
CRRC-Net \small(TIP'22)  & -  & -  & - & - & - & -  & -  & - & - & - & 39.8  & 24.1  & 5.9 & 24.0 \\
SMBD \small {(ECCV'24)}  & \textbf{75.0}  & 61.3   & 41.1  & 14.2 & 47.4  & {78.2}  & 71.0   & 52.5  & 25.2 & 57.4 &- &- &- &- \\
SNPR \small {(TIP'24)}  & 74.3 & 62.8   & 35.7  & 13.7 & 46.6 & 77.2  & 64.3   & 44.0  & 24.5 & 53.1 
&41.3 &\textbf{30.9} &4.8 &{26.5} \\
AAPL \small(AAAI'25)  & 70.3  & 54.4  & 37.7 & \textbf{23.4} & 46.3 & 75.5  & 67.6  & 48.5 & 26.3 & 55.2 & 39.6  & 24.3  & \textbf{5.6} & 24.7 \\
\textbf{Ours} &{72.4} &\textbf{64.5} &\textbf{45.7} &{21.5} &\textbf{51.6}
&\textbf{83.5} &\textbf{73.8} &\textbf{53.5} &\textbf{28.9} &\textbf{61.0}
&\textbf{42.3} &{26.3} &{5.7} &\textbf{26.6} \\
\hline
DCM \small(ICCV'21)  & 59.7  & 38.3  & 21.9  & 18.1  & 33.7 & 63.2  & 46.8  & 20.9  & 5.8  & 34.9 & - & - & - & - \\
{HR-Pro} \small(AAAI'24)  & {72.6}  & {61.1}  & {37.3}  & 17.5  & {47.3}  
& {78.5}  & {72.1}  & {55.3}  & {26.1}  & {59.4}
& {42.8}  & {27.2}  & \textbf{8.0} & {27.1} \\
{TSPNet} \small(CVPR'24) & {74.6}  & {60.9}  & {39.5}  & {16.6}  & {49.0}  
& {83.8}  & {73.0}  & {51.1}  & {23.8}  & {59.6}
& {-}  & {-}  & {-} & {-} \\
\textbf{Ours}$^{\dagger}$ &\textbf{74.6} &\textbf{66.8} &\textbf{47.3} &\textbf{23.8} &\textbf{53.9}
&\textbf{84.5} &\textbf{78.1} &\textbf{60.3} &\textbf{29.1} &\textbf{64.2}
&\textbf{44.5} &\textbf{27.8} &{6.1} &\textbf{28.0} \\

\hline 
\hline

\end{tabular}
}
\label{table:multi_benchmark}
\end{table}

\subsection{Comparison with State-of-The-Art Methods}
\noindent\textbf{THUMOS14.}
Table~\ref{table:thumos_benchmark} reports the comparison results on THUMOS14 under different supervision settings. Without additional proposal-based boundary refinement, our method achieves an average mAP of 60.0\% over IoU thresholds ranging from 0.1 to 0.7. This result is higher than that of SNPR (55.1\%), the best-performing non-proposal-based point-supervised method. Compared with the strongest video-level weakly-supervised method NoCo (50.9\%), our approach also achieves a considerable performance advantage.

With the incorporation of proposal-based boundary refinement, the average mAP further increases from 60.0\% to 63.0\%. This result exceeds those of HR-Pro (60.3\%) and TSPNet (57.4\%), demonstrating the effectiveness of the additional boundary adjustment strategy. Furthermore, our method achieves an average mAP of 54.5\% over IoU thresholds of 0.3--0.7, surpassing QROT (52.1\%) and even the fully-supervised method AFSD (52.0\%). These comparisons demonstrate the competitive performance of our approach under point-level supervision.

\noindent\textbf{GTEA, BEOID, and ActivityNet-1.3.}
We additionally evaluate our approach on GTEA, BEOID, and ActivityNet-1.3, with the results summarized in Table~\ref{table:multi_benchmark}. On GTEA and BEOID, our method obtains average mAPs of 51.6\% and 61.0\%, respectively, compared with 47.4\% and 57.4\% achieved by SMBD. After applying proposal-based boundary refinement, the corresponding results increase to 53.9\% and 64.2\%, both exceeding those of TSPNet (49.0\% on GTEA and 59.6\% on BEOID).

On the large-scale ActivityNet-1.3 dataset, our method achieves an average mAP of 26.6\% without boundary refinement, which is comparable to SNPR (26.5\%). At an IoU threshold of 0.5, our result reaches 42.3\%, slightly higher than SNPR (41.3\%). By incorporating proposal-based boundary refinement, the average mAP further increases to 28.0\%, outperforming both HR-Pro (27.1\%) and SNPR (26.5\%). Although our method does not achieve the best result at every individual IoU threshold, it delivers the highest average mAP among the compared methods.

Overall, the experimental results across the four benchmarks demonstrate the effectiveness and generalization capability of the proposed approach. In addition, the improvements observed after applying proposal-based boundary refinement across all four datasets further verify its contribution to temporal action localization.

\begin{table}[H]
\centering
\caption{Ablation study of different components of the proposed class-aware background modeling on THUMOS14.}
\resizebox{0.9\textwidth}{!}{
\begin{tabular}{l|ccc}
    \hline\hline
    \multirow{2}{*}{Ablation Setting} & \multicolumn{3}{c}{AVG mAP@IoU (\%)} \\
    & [0.1:0.5] & [0.3:0.7] & [0.1:0.7] \\
    \hline
    Baseline & 67.4 & 46.9 & 56.2 \\
    + Class-Aware BG Supervision & 69.2 & 49.3 & 58.1 \\
    + Self-Attention (w/o BG Prototypes) & 70.5 & 50.6 & 59.4 \\
    Class-Aware BG (w/o Score Fusion) & 70.6 & 49.9& 59.1 \\
    Full Model & 70.9 & 51.5 & 60.0 \\
    \hline\hline
\end{tabular}
}
\label{table:ablation_ccbm}
\end{table}

\subsection{Ablation Study}

\noindent\textbf{Contribution of each component.}
To investigate the contributions of different components in the proposed CABM, we conduct a series of ablation experiments on THUMOS14, with the results presented in Table~\ref{table:ablation_ccbm}.

Starting from the baseline (Row~1), incorporating class-aware background supervision improves the average mAP (0.1:0.7) from 56.2\% to 58.1\% (Row~2). This result indicates that associating background snippets with specific action categories helps the model distinguish category-related background patterns and improves temporal action localization.

We further examine the effect of feature enhancement. The configuration with self-attention but without background prototypes achieves an average mAP (0.1:0.7) of 59.4\% (Row~3), compared with 56.2\% for the baseline. This suggests that attention-based feature enhancement contributes to more discriminative snippet representations. Meanwhile, the class-aware background modeling configuration without score fusion obtains an average mAP of 59.1\% (Row~4), demonstrating the effectiveness of incorporating category-specific background information.

When all components are combined, the full model achieves the best performance, with average mAP scores of 70.9\% (0.1:0.5), 51.5\% (0.3:0.7), and 60.0\% (0.1:0.7). Compared with the configuration without score fusion (Row~4), the full model improves the average mAP (0.1:0.7) from 59.1\% to 60.0\%. A more noticeable improvement is observed under stricter IoU thresholds, where the average mAP (0.3:0.7) increases from 49.9\% to 51.5\%. These results further demonstrate the contribution of score fusion to the overall localization performance.

Overall, the ablation results demonstrate the effectiveness of the individual components and their combination in the proposed CABM framework.

\noindent\textbf{Sensitivity Analysis of the CABM Loss Weight.}
Table~\ref{table:ablation_lambda_cabm} reports the performance of the proposed method under different CABM loss weights. As the CABM loss weight increases from 0.5 to 2.0, the average mAP gradually improves from 59.7\% to 60.0\%, with only minor variations. However, further increasing the weight to 2.5 results in an absolute drop of 0.5\% in average mAP. This suggests that an excessively large loss weight may affect the balance among different optimization objectives. These results support setting the CABM loss weight to 2.0 in our experiments.

\begin{table}[H]
\centering
\caption{Ablation of the hyperparameter $\lambda_{cabm}$ on THUMOS14.}
\resizebox{0.5\textwidth}{!}{
\begin{tabular}{c|cccc|c}
    \hline\hline
    \multirow{2}{*}{$\lambda_{cabm}$} & \multicolumn{4}{c|}{mAP@IoU (\%)} & \multirow{2}{*}{\textbf{AVG}} \\
    \cline{2-5}
    & 0.1 & 0.3 & 0.5 & 0.7 & \\
    \hline
    0.5 & 83.3 & 73.5 & 53.5 & 23.2 & 59.7 \\
    1.0 & 83.8 & 73.2 & 53.7 & 23.8 & 59.8 \\
    1.5 & 83.9 & 73.7 & 53.6 & 23.2 & 59.9 \\
    2.0 & 83.1 & 73.8 & 53.7 & 24.2 & 60.0 \\
    2.5 & 83.8 & 73.2 & 53.2 & 22.8 & 59.5 \\
    \hline\hline
\end{tabular}
}
\label{table:ablation_lambda_cabm}
\end{table}

\noindent\textbf{Sensitivity Analysis of the Background Selection Threshold.} As shown in Table~\ref{table:ablation_theta_cabm}, we evaluate the proposed method with different background selection thresholds. As the threshold increases from 0.70 to 0.85, the average mAP gradually improves from 59.2\% to 60.0\%. When the threshold is further increased to 0.90 and 0.95, the performance slightly decreases to 59.9\% and 59.5\%, respectively. This indicates that an appropriate threshold is important for selecting reliable background snippets, while an overly high threshold may limit the effectiveness of background modeling. Overall, the threshold of 0.85 achieves the best average mAP. The results suggest that 0.85 is a suitable choice for the background selection threshold.

\begin{table}[H]
\centering
\caption{Ablation of the background selection threshold on THUMOS14.}
\resizebox{0.5\textwidth}{!}{
\begin{tabular}{c|cccc|c}
    \hline\hline
    \multirow{2}{*}{$\theta_{cabm}$} & \multicolumn{4}{c|}{mAP@IoU (\%)} & \multirow{2}{*}{\textbf{AVG}} \\
    \cline{2-5}
    & 0.1 & 0.3 & 0.5 & 0.7 & \\            
    \hline
    0.70 & 82.3 & 72.4 & 53.4 & 23.7 & 59.2 \\
    0.75 & 82.4 & 73.1 & 53.8 & 23.7 & 59.4 \\
    0.80 & 83.0 & 73.4 & 53.0 & 23.4 & 59.6 \\
    0.85 & 83.1 & 73.8 & 53.7 & 24.2 & 60.0 \\
    0.90 & 83.0 & 73.6 & 53.9 & 24.0 & 59.9 \\
    0.95 & 83.2 & 72.8 & 53.6 & 23.2 & 59.5 \\
    \hline\hline
\end{tabular}
}
\label{table:ablation_theta_cabm}
\end{table}

\noindent\textbf{Impact of Different Feature Extractors.}
To investigate the compatibility of our proposed framework with different visual representations, we evaluate its localization performance using various feature extractors on THUMOS14, as reported in Table~\ref{table:ablation_studies_feature}.
Among the variants of Video Swin Transformer~\cite{video_swin}, reducing the temporal window size from 16 to 8 improves the average mAP from 56.3\% to 56.6\%, while adopting a larger pre-training dataset (K600) further increases it to 57.1\%.
Despite being pre-trained on K400, I3D achieves an average mAP of 60.0\%, outperforming all Video Swin variants. This advantage may be attributed to the complementary appearance and motion information provided by RGB and optical flow features.
VideoMAEv2~\cite{videomaev2} delivers the best performance across all reported IoU thresholds, achieving an average mAP of 64.6\% with an absolute improvement of 4.6\% over I3D. This improvement highlights the benefits of powerful visual representations learned through large-scale self-supervised pre-training and subsequent fine-tuning on K710.
For consistency with previous studies and fair comparison, we adopt I3D as the default feature extractor throughout our experiments.

\begin{table}[H]
\centering
\caption{Ablation of different feature extractors on THUMOS14.}
\resizebox{0.7\textwidth}{!}{
\begin{tabular}{c|c|cccc|c}
    \hline\hline
    \multirow{2}{*}{Feature Type} &\multirow{2}{*}{Pretrain} & \multicolumn{4}{c|}{mAP@IoU (\%)}  & \textbf{AVG} \\
    &  & 0.1  & 0.3  & 0.5  & 0.7 & [0.1:0.7] \\
    \hline
      {I3D (default)}&K400 & 83.1 & 73.8 & 53.7 & 24.2 & 60.0 \\
      {Video Swin}{$^{16\times7\times7}$} & K400&80.4 & 69.7 & 49.7 & 21.4 & 56.3 \\
      {Video Swin}{$^{8\times7\times7}$} & K400&80.7 & 69.5 & 50.7 & 22.3 & 56.6 \\
      {Video Swin}{$^{8\times7\times7}$} & K600&81.5 & 71.3 & 50.1 & 20.3 & 57.1 \\
      {VideoMAEv2} & K710&86.7 & 79.0 & 58.5 & 28.0 & 64.6 \\
    \hline\hline
\end{tabular}
}
\label{table:ablation_studies_feature}
\end{table} 

\noindent\textbf{Impact of Point Annotation Strategies.}
Table~\ref{table:ablation_studies_point} compares the localization performance of our method under different point annotation strategies on THUMOS14.
Manual annotation and uniform sampling achieve average mAPs of 57.0\% and 58.4\%, respectively, potentially due to the ambiguity introduced by some annotated points near action boundaries.
Center sampling mitigates this ambiguity by focusing on more representative action regions, improving the average mAP to 59.3\%.
Gaussian sampling further balances the representativeness and temporal diversity of annotated points, yielding the highest average mAP of 60.0\%.

\begin{table}[H]
\centering
\caption{Ablation of the point-level annotations from different distributions on THUMOS14.}
\resizebox{0.6\textwidth}{!}{
\begin{tabular}{c|cccc|c}
    \hline\hline
    \multirow{2}{*}{Point Distribution} & \multicolumn{4}{c|}{mAP@IoU (\%)}  & \textbf{AVG} \\
      & 0.1  & 0.3  & 0.5  & 0.7 & [0.1:0.7] \\
    \hline
      {Manual} & 80.0 & 69.6 & 51.2 & 22.4 & 57.0 \\
      {Uniform} & 81.0 & 70.8 & 52.7 & 23.1 & 58.4 \\
      {Center} & 83.2  & 72.8 & 52.9 & 23.7 & 59.3 \\
      {Gaussian (default)} & 83.1 & 73.8 & 53.7 & 24.2 & 60.0 \\
    \hline\hline
\end{tabular}
}
\label{table:ablation_studies_point}
\end{table}

\subsection{Qualitative Results}

\begin{figure}[H]
    \centering
    \begin{subfigure}[b]{0.49\textwidth}
        \centering
        \includegraphics[width=\linewidth]{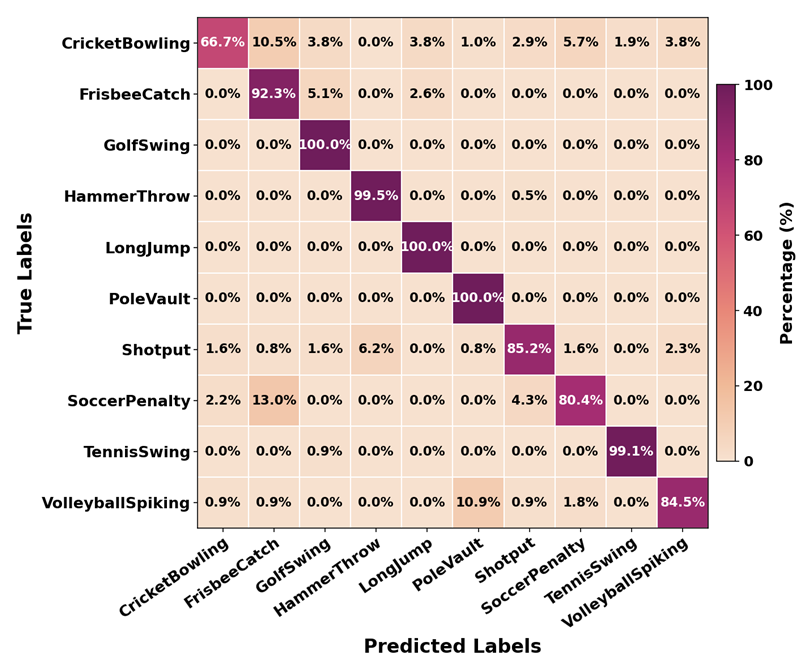}
        \caption{Representative background snippets}
        \label{fig:background_point}
    \end{subfigure}
    \hfill
    \begin{subfigure}[b]{0.49\textwidth}
        \centering
        \includegraphics[width=\linewidth]{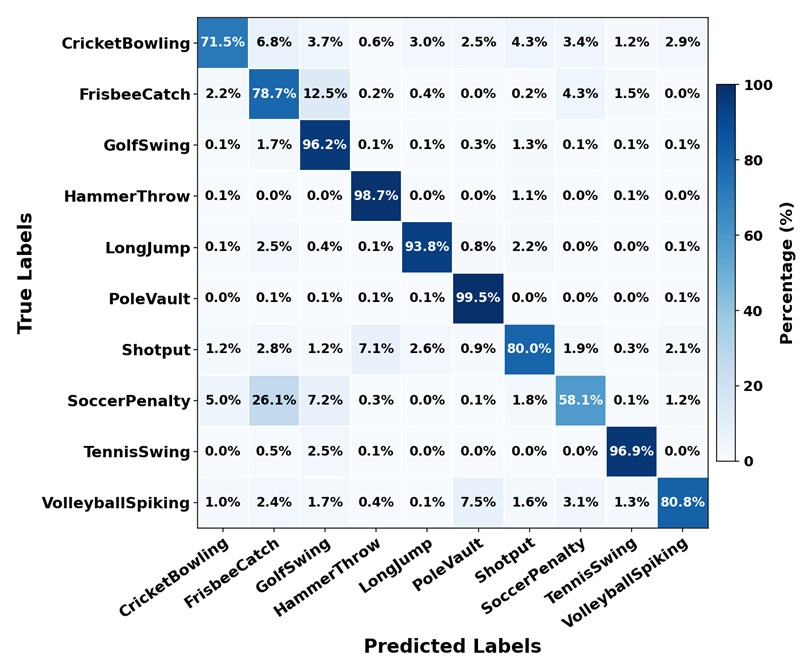}
        \caption{All eligible background snippets}
        \label{fig:background_all}
    \end{subfigure}
    \caption{Normalized confusion matrices for fine-grained background classification across ten selected action categories on THUMOS14. (a) The snippet with the highest background confidence score in each eligible background region is selected if its score is at least 0.75. (b) All snippets within eligible background regions are evaluated regardless of their background confidence scores. Each row is normalized to 100\%.}
    \label{fig:background_confusion}
\end{figure}

\noindent\textbf{Visualization of Class-Aware Background Predictions.}
To examine the discriminative capability of the proposed CABM, we visualize the normalized confusion matrices of fine-grained background classification across ten selected action categories on THUMOS14, as illustrated in Figure~\ref{fig:background_confusion}.
In the absence of explicit background annotations, background labels are inferred from adjacent ground-truth action instances, with intervals between instances of different categories excluded to reduce ambiguity.
As shown in Figure~\ref{fig:background_confusion}(a), the predictions exhibit a pronounced diagonal distribution, with GolfSwing, LongJump, and PoleVault achieving a recall of 100\%.
A similar diagonal pattern can also be observed in Figure~\ref{fig:background_confusion}(b), where all eligible background snippets are considered.
Despite some confusion between categories with potentially similar contextual characteristics, such as SoccerPenalty and FrisbeeCatch, most background categories remain well distinguished.
These results suggest that background snippets contain discriminative category-specific information, supporting our motivation for explicitly modeling background diversity in point-supervised temporal action localization.

\begin{figure}[H]
\centering
\includegraphics[width=\linewidth]{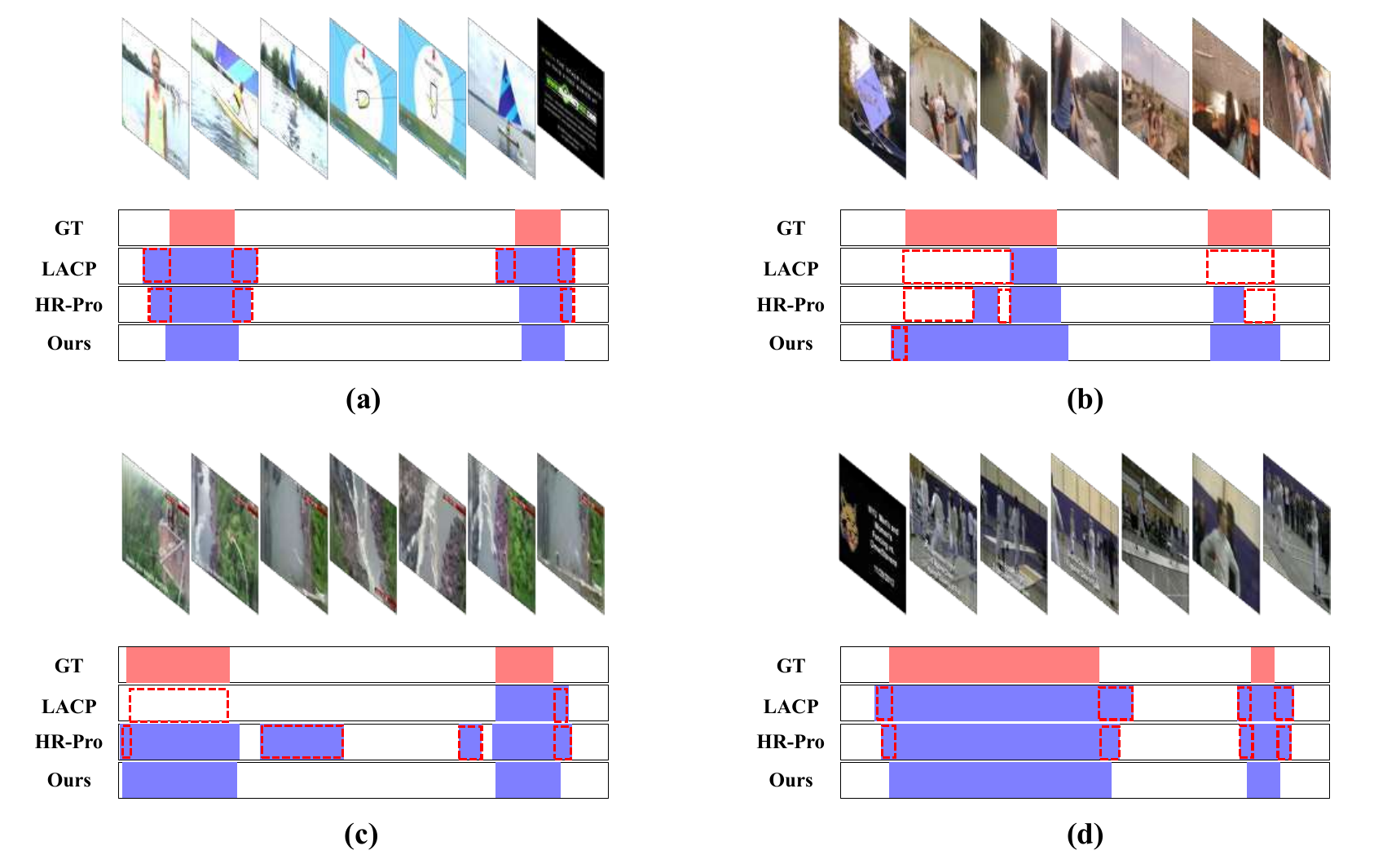}

\caption{Qualitative comparison of our proposed method with HR-Pro~\cite{HR-Pro} and LACP~\cite{LACP} on ActivityNet-1.3.
Four representative examples from different action classes are presented, including ``Sailing'', ``Canoeing'', ``Bungee Jumping'', and ``Doing Fencing''.
Prediction errors are highlighted with red dashed boxes.
Compared with the existing methods, our method produces more accurate temporal localization results, achieving higher IoUs with the ground-truth segments.
}
\label{fig:quality_result}

\end{figure}

\noindent\textbf{Qualitative comparison.}
Figure~\ref{fig:quality_result} presents a qualitative comparison of our method with LACP and HR-Pro on four test videos from ActivityNet-1.3.
The results demonstrate that our method achieves more accurate temporal action localization, particularly in terms of action instance completeness and temporal boundary precision.
Taking Figure~\ref{fig:quality_result} (a) as an example, both LACP and HR-Pro successfully detect the two action instances, but their predictions contain redundant temporal segments beyond the ground-truth boundaries. In contrast, our method produces predictions that are more closely aligned with the ground-truth segments.
In Figure~\ref{fig:quality_result} (b), LACP detects only a partial segment of the first action instance and completely misses the second one. HR-Pro also produces incomplete predictions for both instances. By comparison, our method successfully captures both action instances with more accurate temporal boundaries.
In Figure~\ref{fig:quality_result} (c), LACP fails to detect the first action instance and produces an inaccurate prediction for the second one. Although HR-Pro detects both instances, it introduces additional false positives in the background regions between them. In contrast, our method accurately localizes both action instances while avoiding these spurious predictions.
Finally, in Figure~\ref{fig:quality_result} (d), both LACP and HR-Pro exhibit considerable boundary deviations, with their predictions extending beyond the ground-truth segments. Our method achieves better temporal alignment with the ground-truth annotations, yielding more precise localization results.
Overall, these qualitative comparisons demonstrate the effectiveness of our method in improving action instance detection and temporal boundary localization.

 \section{Conclusion}

In this paper, we proposed Class-Aware Background Modeling (CABM) for point-supervised temporal action localization (PTAL), aiming to address the limitations of conventional class-agnostic background modeling. Unlike existing approaches that treat all background snippets as a unified category, CABM exploits category-specific background information to provide complementary cues for distinguishing action instances from confusing background regions. Specifically, we introduced class-aware pseudo-background labels to supervise a class-aware background classifier, enabling fine-grained discrimination of background snippets associated with different action categories. Meanwhile, class-aware background prototypes were constructed to capture category-specific background patterns and enhance snippet representations. Furthermore, we combined class-aware background predictions with conventional class-agnostic background predictions to jointly exploit generic and category-specific background information. Extensive experiments on four widely used benchmarks, including THUMOS14, GTEA, BEOID, and ActivityNet-1.3, demonstrate the effectiveness of CABM and its advantages over existing approaches. In future work, we will explore more robust class-aware background modeling strategies to further improve temporal action localization under sparse supervision.

\section*{CRediT authorship contribution statement}
\textbf{Yunchuan Ma}: Writing -- review \& editing, Writing -- original draft, Visualization, Validation, Software, Methodology, Formal analysis, Project administration, Data curation.
\textbf{Laiyun Qing}: Writing -- review \& editing, Resources, Supervision, Funding acquisition.
\textbf{Guorong Li}: Resources, Formal analysis.
\textbf{Qingming Huang}: Resources.

\bibliographystyle{elsarticle-num}
\bibliography{main}

\end{document}